\documentclass{arxivtmpl}
\usepackage[T1]{fontenc}
\usepackage{etoolbox}

\newcommand{\gfill}[1]{}
\newcommand{\gmlronly}[1]{}%

\usepackage{colortbl}
\definecolor{kblue}{HTML}{1F77B4}
\definecolor{korange}{HTML}{F28E2B}
\definecolor{kgray}{HTML}{808285}
\definecolor{ksalmon}{HTML}{EA7E73}
\definecolor{kteal}{HTML}{5FB6BD}
\definecolor{kink}{HTML}{262626}
\definecolor{kbox}{HTML}{D1D3D4}
\definecolor{tintblue}{HTML}{D2E6FF}
\definecolor{tintorange}{HTML}{FFF0D2}
\definecolor{tintgreen}{HTML}{D2F5D2}
\definecolor{tintgood}{HTML}{EBFFEB}
\definecolor{tintbad}{HTML}{FFEBEB}
\definecolor{tintdefault}{HTML}{E6E7E8}

\newcommand{\preprintmode}{}
\renewcommand{\gfill}[1]{#1}
\renewcommand{\gmlronly}[1]{#1}
\definecolor{titlered}{HTML}{A90533}
\renewcommand{\titlefont}{\normalfont\bfseries\fontsize{21}{26}\selectfont\color{titlered}}

\renewcommand{\Affilfont}{\sffamily\mdseries}

\makeatletter
\def\fps@figure{htbp}\def\fps@table{htbp}
\let\gmlr@figure\figure \renewcommand{\figure}[1][]{\gmlr@figure[htbp]}
\expandafter\let\expandafter\gmlr@figurestar\csname figure*\endcsname
\expandafter\renewcommand\csname figure*\endcsname[1][htbp]{\gmlr@figurestar[#1]}
\let\gmlr@table\table \renewcommand{\table}[1][]{\gmlr@table[htbp]}
\makeatother
\newcommand{\sidecaptionstyle}{%
  \captionsetup{skip=0pt,justification=justified,singlelinecheck=false}%
  \setlength{\emergencystretch}{1em}}
\crefname{subtable}{Table}{Tables}
\Crefname{subtable}{Table}{Tables}

\title{Can Image Generators Learn Visual~Text~Reasoning?}
\author[1]{Suhao Yu$^{*}$}
\author[1]{Yong-Hyun Park$^{*}$}
\author[1]{Joon Hyeok Kim}
\author[1]{Jiatao Gu}
\affil[1]{University of Pennsylvania}
\usepackage{fontawesome5}
\newcommand{\linkitem}[3]{\mbox{\href{#1}{\color{black}#2\,\underline{\textbf{#3}}}}}%
\authornote{{\fontsize{9}{11}\selectfont$^{*}$Equal contribution.}\\[4pt]
  {\fontsize{10}{12}\selectfont\linkitem{https://suhaoyu1020.github.io/visual-text-reasoning/}{\faGlobe}{Project Page}\hspace{2em}\linkitem{https://github.com/SuhaoYu1020/visual-text-reasoning}{\faGithub}{Code}}}

\makeatletter
\g@addto@macro\normalsize{\advance\baselineskip 0pt plus 0.45pt\relax}
\makeatother
\begin{document}
\normalsize
\flushbottom
\maketitle
\thispagestyle{firstpagestyle}

\newcommand{\teaserabove}{}
\begin{figure}[t]
  \centering
  \includegraphics[width=\linewidth]{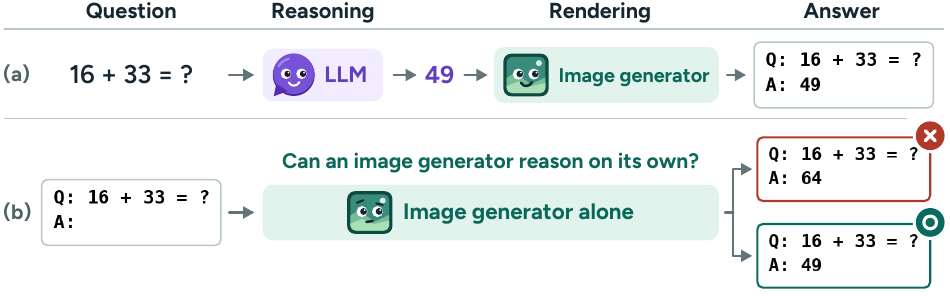}
  \caption{\textbf{Who computes the sum?} (a) An LLM supplies the answer for an image generator to render. (b) Given only the question image, two diffusion models produce equally legible answers. The model trained with the standard schedule writes 64, while the one trained with shift 15 writes 49.}
  \label{fig:teaser}
\end{figure}

\begin{abstract}
Image generators have shown impressive results across visual generation.
Yet in most systems a language model does the reasoning, and the image generator only renders the result.
We ask whether an image generator can reason by itself, and study visual text reasoning, in which both the question and the answer are images.
Surprisingly, a diffusion model trained with the standard recipe fails even at two-digit addition and writes legible but wrong sums.
To understand why, we examine three design choices, the training objective, the representation and the architecture.
First, reasoning is learned where the gradients of a correct and a wrong answer differ.
At low noise the image still shows the answer, so the two gradients are almost the same.
A noise schedule that trains where they differ raises the accuracy from 2.8\% to 99.9\%.
Second, when each answer is drawn in many fonts and poses, the model easily overfits, most of all when different answers overlap in the latent.
The VAE latent mixes them and reaches 9.3\% on new questions, whereas SigLIP2 keeps them apart and reaches 86\%.
Third, denoising generators need careful noise control, the right noise shift for the diffusion model and the right prefix noise for its autoregressive variant.
STARFlow, an autoregressive normalizing flow, needs neither and writes far more fluent text when it continues a story.
We also find an inner chain of thought when generating images, as the diffusion model solves multiplication once it writes the partial products in the same image.
Together, these choices decide whether an image generator computes the text it draws or only renders it.\gfill{ We study these choices one at a time on a small set of diagnostic tasks.}
\end{abstract}

\section{Introduction}
\label{sec:intro}

\ifdefined\teaserabove\else\begin{figure}[t]
  \centering
  \includegraphics[width=\linewidth]{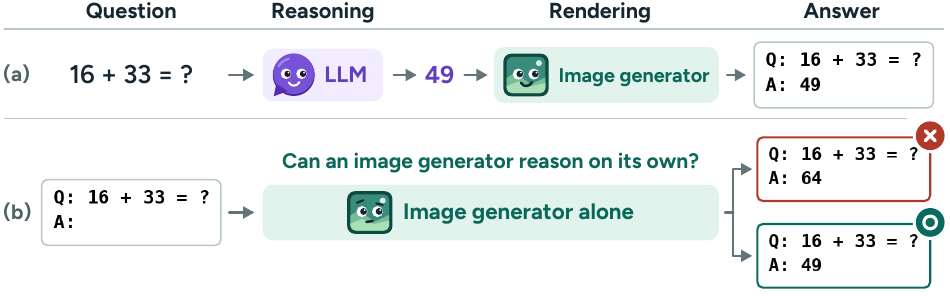}
  \caption{\textbf{Who computes the sum?} (a) An LLM supplies the answer for an image generator to render. (b) Given only the question image, two diffusion models produce equally legible answers. The model trained with the standard schedule writes 64, while the one trained with shift 15 writes 49.}
  \label{fig:teaser}
\end{figure}
\fi

Image generators~\cite{ho2020denoising,song2021score,dhariwal2021diffusion,tian2024visual,gu2025starflow} have shown impressive results across visual generation, from text-to-image synthesis, where a prompt is turned into a realistic image~\cite{rombach2022high,saharia2022photorealistic,esser2024scaling,wu2025qwenimage}, to spatial reasoning tasks~\cite{wewer2025spatial}.
Many recent text-to-image systems rely on a language model to rewrite the prompt~\cite{hao2023optimizing}, plan the layout~\cite{lian2024llm,yang2024mastering} or reason step by step~\cite{fang2025got}, and leave only image generation to the diffusion model~\cite{pan2025transfer,chen2025blip3o}.
Recent work asks whether diffusion models can reason on their own~\cite{wewer2025spatial,kim2026mechanistic,wiedemer2025video,newman2026video}.
However, they still struggle with semantic understanding, from miscounting objects~\cite{ghosh2023geneval,guo2025text} to failing visual Sudoku~\cite{wewer2025spatial}.
Prior work attributes such failures to the text encoder~\cite{liu2023character,zhang2025compass}, the sampling process~\cite{newman2026video,dai2026endocot,wewer2025spatial} or the learned distribution~\cite{aithal2024understanding}, which explains how trained models generate but leaves open what in training decides whether a diffusion model learns the content of what it draws.
This open question is the starting point of our study.\gfill{ We describe the problem and our findings in the following.}

In this work, we pose two-digit addition, long a testbed for how language models learn rules~\cite{power2022grokking,nanda2023progress,lee2024teaching}, as an image generation task to study how a diffusion model learns semantics during training.
We call this problem visual text reasoning, in which the question and the answer are both images and no text enters or leaves the model.
Surprisingly, \cref{fig:teaser} shows that a diffusion model trained with the standard recipe~\cite{esser2024scaling} fails even at this simple task within the budget and writes legible but wrong sums.
To understand why, we examine the three design choices behind an image generative model, the training objective, the representation and the architecture.
We study them one at a time below\gfill{, in the order in which we listed them here}.

We design four tasks to examine these choices.
The simplest one is simple addition, in which each question has one answer drawn in one way.
However, images with the same meaning usually differ in appearance~\cite{sadat2024cads,corso2023particle}.
We capture this in stylized addition, where each answer is drawn in many fonts and poses that change its look but not its value.
Two-digit multiplication is harder to compute, since its product is the sum of several partial products.
All three still follow a single rule.
To test real semantics, the last task, text continuation, asks the model to continue a story from TinyStories~\cite{eldan2023tinystories} rendered as an image.
We describe each of these tasks in more detail in \cref{sec:tasks}\gfill{, after the definitions that they all rely on}.

We begin with the objective on simple addition and compare the training gradients of a correct and a wrong answer on the same noisy image.
We find that the two gradients are nearly identical at low noise, where the image still shows the answer, and differ only at the noise levels that hide it.
We then move the schedule toward the noise levels where the gradients differ and find that the model learns the task only with enough training there.
On stylized addition, where each answer comes in many fonts and poses, the model tends to overfit, and it fails on new questions more often as the appearance varies more.
The cause lies in the representation, as the VAE latent~\cite{rombach2022high} mixes the renderings of different answers.
To investigate more latent spaces, we test three representation encoders and find that in each of them the model learns less of the rule as the appearance moves different answers closer together.
Finally, we change the architecture and compare with autoregressive generators that write the image token by token instead of denoising it as a whole.
We find that the two denoising generators need careful noise control, the right noise shift for the diffusion model and the right prefix noise for its autoregressive variant.
The autoregressive normalizing flow STARFlow~\cite{gu2025starflow} needs neither.
On text continuation, a well-controlled noise shift again helps the diffusion model, yet it remains far behind STARFlow.
Its order of generation matters as well, since column order finishes each character before the next and writes more fluent text than raster order.
We also find an inner chain of thought when generating images. On two-digit multiplication, the diffusion model fails when it writes the product directly and succeeds once it writes the partial products in the same image.
All of our models are trained from scratch on synthetic images\gfill{ that we render ourselves}.

\section{Related Work}
\label{sec:related}

\paragraph{Image generative models.}
Image generative models have made rapid progress in text-to-image synthesis and image editing~\cite{rombach2022high,saharia2022photorealistic,esser2024scaling,wu2025qwenimage,brooks2023instructpix2pix}.
Behind this progress are three design choices, the training objective, the representation and the architecture.
Diffusion models learn to reverse a gradual noising process~\cite{ho2020denoising,song2021score}, and flow matching and rectified flow regress a velocity between noise and data~\cite{lipman2023flow,liu2023flow}.
The noise schedule and the loss weighting decide which noise levels are trained the most~\cite{karras2022elucidating,hang2023efficient,chen2023importance,hoogeboom2023simple,esser2024scaling}.
Normalizing flows instead maximize the exact likelihood of the data~\cite{zhai2024normalizing,gu2025starflow}.
These objectives are applied to pixels~\cite{hoogeboom2023simple,li2025back}, to the latent of a reconstruction autoencoder~\cite{rombach2022high}, or to latents aligned with or taken from a representation encoder~\cite{yu2025repa,zheng2025diffusion,tong2026scaling}.
Architectures differ in the order of generation.
U-Nets and diffusion transformers generate the whole image jointly~\cite{dhariwal2021diffusion,peebles2023scalable,esser2024scaling}, and autoregressive models generate it one part after another~\cite{tian2024visual,li2024autoregressive,gu2025starflow}.
These design choices are usually compared by image quality, and in this work we ask instead how each of them affects whether a model computes the content of what it draws.

\paragraph{Visual text reasoning with image generative models.}
A growing body of work asks whether image generative models capture the content of what they generate.
Text-to-image models remain unreliable at counting, spatial relations and rendered text~\cite{ghosh2023geneval,guo2025text,zhang2025compass,liu2023character}, and video models are probed for physical understanding and reasoning~\cite{kang2025far,motamed2026physics,wiedemer2025video,newman2026video}.
Work on text rendering aims at drawing a given string legibly~\cite{chen2023textdiffuser,liu2023character}, whereas reasoning requires the model to decide what to write.
Other work applies denoising models to reasoning problems directly, such as Sudoku and other constrained tasks~\cite{wewer2025spatial,drozdova2026let,dai2026endocot}.
A separate line of work treats language itself as images.
PIXEL~\cite{rust2023language} and CLIPPO~\cite{tschannen2023clippo} encode rendered text with a vision model, while PIXAR~\cite{tai2024pixar} generates text as pixels autoregressively and GlyphDiffusion~\cite{li2023glyphdiffusion} by diffusion.
Closest to our analysis are controlled synthetic studies of how diffusion models compose and factorize concepts~\cite{okawa2023compositional,park2024emergence,liang2024diffusion}, of when the class of a sample is decided along the diffusion~\cite{biroli2024dynamical,sclocchi2025phase}, and of generalization on modular arithmetic~\cite{kim2026mechanistic}.
Arithmetic likewise serves as a testbed for generalization in language models~\cite{power2022grokking,nanda2023progress,lee2024teaching}.
We instead study text written inside the image, from addition to story continuation.
We then relate the training objective, the representation and the architecture to whether a model really computes its answer or only draws it.

\section{Definitions and Preliminaries}
\label{sec:vtr}

Let $q$ be a question and $\mathcal{Y}(q)$ the set of strings that answer it correctly.
Let $I_q$ be an image that shows $q$, and let $\mathrm{read}(I)$ be the string written in an image $I$.
We define \emph{visual text reasoning} as sampling an image $\hat{I}$ from a generative model $p_\theta$ given $I_q$ alone, such that $\hat{I}$ shows a valid answer,
\begin{equation}
  \hat{I}\sim p_\theta(\,\cdot\mid I_q), \qquad \mathrm{read}(\hat{I})\in\mathcal{Y}(q).
  \label{eq:vtr}
\end{equation}
Text rendering instead gives the model a string $y$ and asks for an image $I$ with $\mathrm{read}(I)=y$~\cite{chen2023textdiffuser,liu2023character}.
In our task, in contrast, the answer is never given, so the model itself has to compute it from $I_q$ and then to render it.\gfill{ This difference is what the rest of this paper studies.}

Both $I_q$ and $\hat{I}$ are images, and no text token enters or leaves the model.
This excludes the reasoning that language models contribute in text-to-image systems~\cite{lian2024llm,yang2024mastering,fang2025got}.
We therefore pose every task as image editing~\cite{meng2022sdedit,brooks2023instructpix2pix}, a mapping from the question image to the answer image.

\paragraph{Evaluation.}
We report two rates over the generated images $\hat{I}$.
Accuracy is the share in which Qwen3-VL-2B~\cite{bai2025qwen3vl} OCR reads a valid answer.
Legibility is the share in which the answer is readable at all, judged by a template reader that matches it against clean renderings.
See \cref{app:setup} for further details on both of these readers\gfill{ and on the settings we use for them}.

\section{Diagnostic Tasks}
\label{sec:tasks}

\begin{figure*}[!t]
  \centering
  \includegraphics[width=\linewidth]{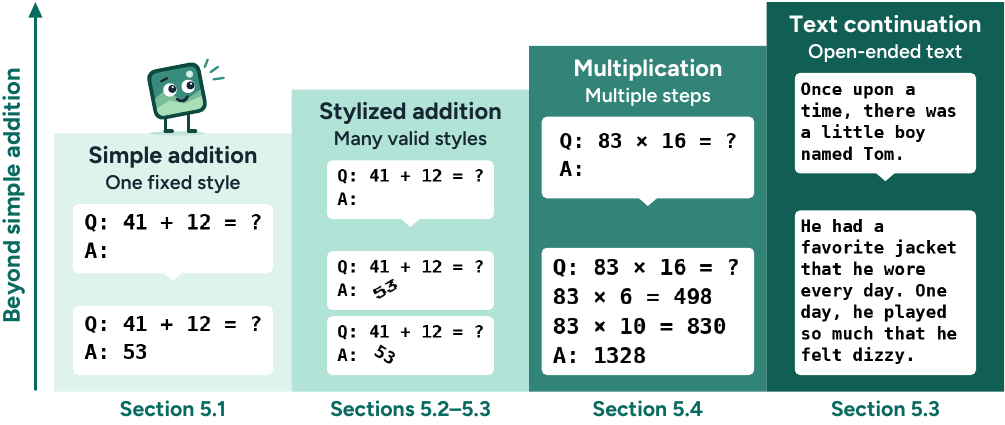}
  \caption{\textbf{Four tasks for visual text reasoning.} For $41+12$, the target shows 53 in a fixed style or in any of several fonts and poses. The multiplication example shows the scratchpad variant with two partial products (\cref{sec:mul}). The story prefix admits many continuations.}
  \label{fig:tasks}
\end{figure*}

\Cref{eq:vtr} defines visual text reasoning through two requirements on the generated image $\hat{I}$.
The image must show a legible string, and this string must lie in the set $\mathcal{Y}(q)$ of valid answers.
We call the first \emph{rendering} and the second \emph{reasoning}, measured by legibility and accuracy.
We ask what decides whether a model trained on this task learns to reason or only to render.
The remainder of this paper is organized around answering this single question.

\Cref{fig:teaser} shows that a diffusion model trained with the standard recipe~\cite{esser2024scaling} fails even on two-digit addition.
It renders clean digits, but they do not become the sum within the training budget.
To find the cause, we turn to the three design choices behind an image generative model, namely the \emph{training objective}, the \emph{representation} and the \emph{architecture}.
We start from this flow matching model~\cite{lipman2023flow,liu2023flow} and change one choice at a time.
We first change the objective and keep the model, then the representation, and last the architecture.
The experiments below follow this same order\gfill{, so that each subsection can be read on its own terms}.

\Cref{fig:tasks} shows the four tasks we use to examine these three design choices.
In \emph{simple addition} of two-digit numbers, each question has one answer, and this answer is drawn in one way.
However, images with the same semantic meaning usually differ in shape and placement, as dogs of different breeds and poses are all dogs~\cite{sadat2024cads,corso2023particle}.
On two-digit addition, we realize this by varying the font and the placement of the answer, which we call its appearance, and name the task \emph{stylized addition}.
Two-digit multiplication is harder to compute than addition, since its product is the sum of several partial products.
All three arithmetic tasks still follow a single simple rule.
To test real semantics, the last task continues a natural-language story rendered as an image~\cite{tai2024pixar,li2023glyphdiffusion}, and we name it \emph{text continuation}.
We now describe the four tasks in detail one by one below, from the simplest one on\gfill{, in the order above}.

\subsection{Simple Addition}
\label{sec:setup-tasks}

We start with the simplest task.
Each question has one answer in a single target image.
The input canvas shows ``Q: $a$ + $b$ = ?'' with $a, b \in \{0, \dots, 99\}$, and the target adds the sum after ``A:''.
We then split all of the questions by their unordered operand pair into 9,000 training and 1,000 held-out test canvases.\gfill{ The remaining tasks below all build on this basic layout.}

\subsection{Stylized Addition}
\label{sec:task-complex}
Stylized addition keeps the single answer and draws it in many appearances.
Eight fonts vary the shape of a digit, and rotations of up to $30^\circ$ and shifts of up to 10 px vary its placement, while its value stays the same.
Each training question comes with $K$ renderings in random fonts and placements, and any rendering of the correct sum counts at test time.
We use both $K=1$ and $K=8$ below.\gfill{ The two settings are studied separately in the later subsections.}

\subsection{Multiplication}
\label{sec:task-mul}
Multiplication keeps the layout of simple addition and changes the rule.
The input canvas shows ``Q: $a$ $\times$ $b$ = ?'' with two two-digit numbers, and the target adds the product after ``A:''.
We split all 8,100 questions by their unordered operand pair into 7,291 training and 809 held-out test canvases.\gfill{ The canvases are otherwise rendered in the same way as before.}

\subsection{Text Continuation}
\label{sec:tinystories}
We use TinyStories~\cite{eldan2023tinystories}, short stories with a limited vocabulary on which small language models already write fluent text.
We split each story into a prefix and a continuation and render both in a monospace font.
The model sees the prefix canvas and generates the continuation canvas.
A prefix naturally admits many valid continuations, so $\mathcal{Y}(q)$ cannot be listed and we score the generated text instead.\gfill{ The measures that we use for this are described next.}

We read each generated canvas with the template reader and score the text on 200 test prefixes.
Fluency is the share of sentences that a language model~\cite{yang2025qwen3} judges fluent.
Perplexity is that of the generated text under a second, smaller language model given the true prefix, where lower is better.\gfill{ We report these measures together in the experiments that follow later.}

\section{Experiments}
\label{sec:investigation}

\label{sec:setup}\label{sec:setup-model}
\begin{figure*}[!t]
    \centering
    \includegraphics[width=\linewidth]{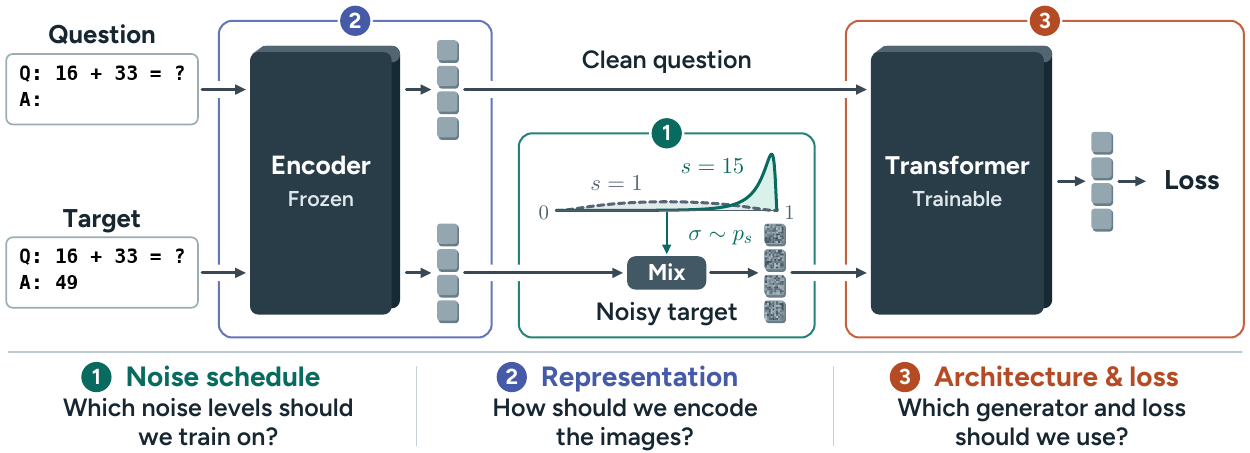}
    \caption{\textbf{Three design choices for visual text reasoning.} The MMDiT baseline illustrates the noise schedule (1), representation (2) and architecture with its loss (3). Larger shifts $s$ favor higher noise levels. MMDiT uses 24 Euler steps at test time. MMDiT and AR DiT use a velocity loss. STARFlow maximizes likelihood at a fixed noise level (\cref{sec:h3}).}
    \label{fig:setup}
\end{figure*}

We now go through the design choices in the order given above.
\Cref{fig:setup} shows the model that we start from.
Following standard latent diffusion~\cite{rombach2022high,esser2024scaling}, we encode both canvases with the frozen VAE of Qwen-Image~\cite{wu2025qwenimage} into latent tokens.
The generator is an MMDiT~\cite{esser2024scaling} trained from scratch that reads the clean input tokens and the noisy target tokens in two separate streams, one for each canvas.\gfill{ The remaining details of the setup are given in the appendix.}

We train it with rectified flow~\cite{liu2023flow,lipman2023flow}.
A target latent $z$ is mixed with Gaussian noise $\epsilon$ into $x_\sigma = (1-\sigma)\,z + \sigma\,\epsilon$, and the network $v_\theta$ predicts the velocity $\epsilon - z$ from $x_\sigma$ and the input latent $c$\gfill{ by minimizing the following squared error over all of its tokens},
\begin{equation}
  \mathcal{L}(\theta) = \mathbb{E}_{z,c,\epsilon,\sigma}\,\big\| v_\theta(x_\sigma, \sigma, c) - (\epsilon - z) \big\|^2 .
  \label{eq:flow}
\end{equation}
The noise level is drawn as $\sigma = \mathrm{sigmoid}(u + \log s)$ with $u\sim\mathcal{N}(0,1)$ and shift $s$.
The standard schedule uses $s=1$ at our resolution, and a larger $s$ moves training toward pure noise~\cite{esser2024scaling}.
Sampling uses the same schedule.
\Cref{app:shift} shows that it does not change the accuracy.

\subsection{Hypothesis 1: Denoising Can Favor Rendering over Reasoning}
\label{sec:h1}

\begin{figure}[htbp]
  \centering
  \begin{minipage}[t]{0.551\textwidth}\vspace{0pt}%
    \centering
    \begin{subfigure}[t]{0.488\linewidth}
      \includegraphics[width=\linewidth,trim={4bp 5bp 120bp 1bp},clip]{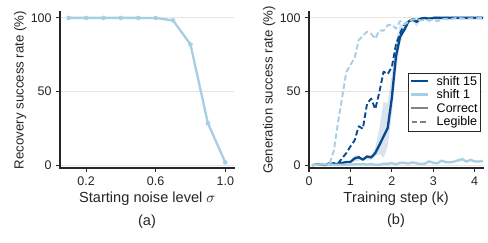}
    \end{subfigure}\hfill%
    \begin{subfigure}[t]{0.488\linewidth}
      \includegraphics[width=\linewidth,trim={123.5bp 5bp 0bp 1bp},clip]{fig/noise_phenomenon.pdf}
    \end{subfigure}
  \end{minipage}\hfill%
  \begin{minipage}[t]{0.417\textwidth}\vspace{1.6pt}%
    \sidecaptionstyle
    \caption{\textbf{Answer recovery and generation.}\\[1pt]
    (a) We add noise to the VAE latent of the answer image. For the model trained with shift 1, the chance of recovering the correct sum drops sharply above $\sigma\approx0.7$.\\[1pt]
    (b) For samples drawn from pure noise, OCR scores the sums (solid). A template match with margin $>0.15$ counts as legible (dashed, \cref{app:reader}). Lines and bands give the mean and range across three seeds.}
    \label{fig:noise-phenomenon}
  \end{minipage}
\end{figure}

\paragraph{Failure of the standard schedule.}
\label{sec:noise-sec}
We begin with the training objective, the first of the design choices, and study it on the simplest of our diagnostic tasks.
On simple addition, we first train the model with the standard logit-normal schedule~\cite{esser2024scaling}, shift 1.
\Cref{fig:noise-phenomenon}b shows that its answers become legible early but stay wrong within the training budget.
We then give this model the correct answer noised to level $\sigma$ and let it denoise the remaining steps.
\Cref{fig:noise-phenomenon}a shows that it keeps this answer only when it starts from $\sigma\leq0.7$.
It can finish an answer that the canvas already shows, but not produce one from pure noise.
The same figure shows that with shift 15, a schedule that trains mostly at the noise levels above this point, the model solves the task.
\Cref{app:train} gives the training budget, and it is the same for both models.

\label{sec:base}
\label{sec:noise}

\label{sec:noise-gradsim}

\paragraph{Gradient similarity.}
Shift 1 and shift 15 differ only in the noise schedule, so we ask which noise levels teach the model to compute the sum.
Accuracy cannot answer this, since it scores a model after training on all noise levels together.
A training sample changes the model only through its gradient, which we therefore examine at each noise level.
A denoising objective asks the model to restore a canvas from its noisy version.
When little noise is added, the noisy canvas still shows the answer, and the model can restore it by copying.
A wrong answer would be copied just as well, which suggests that such samples carry no signal about the sum.
We test this with gradient similarity, the cosine between the gradients of two samples, a standard tool for analyzing whether samples drive the model in the same direction~\cite{fort2019stiffness,chatterjee2020coherent,yu2020gradient,pruthi2020estimating}.
We replace the answer on a training canvas by a wrong one and keep others fixed.
If the two gradients agree, samples at this noise level cannot teach the model to tell a correct answer from a wrong one.
The shift ablation below then tests this\gfill{ once more} by \gfill{a direct }intervention.

\begin{figure*}[!t]
  \centering
  \includegraphics[width=\linewidth]{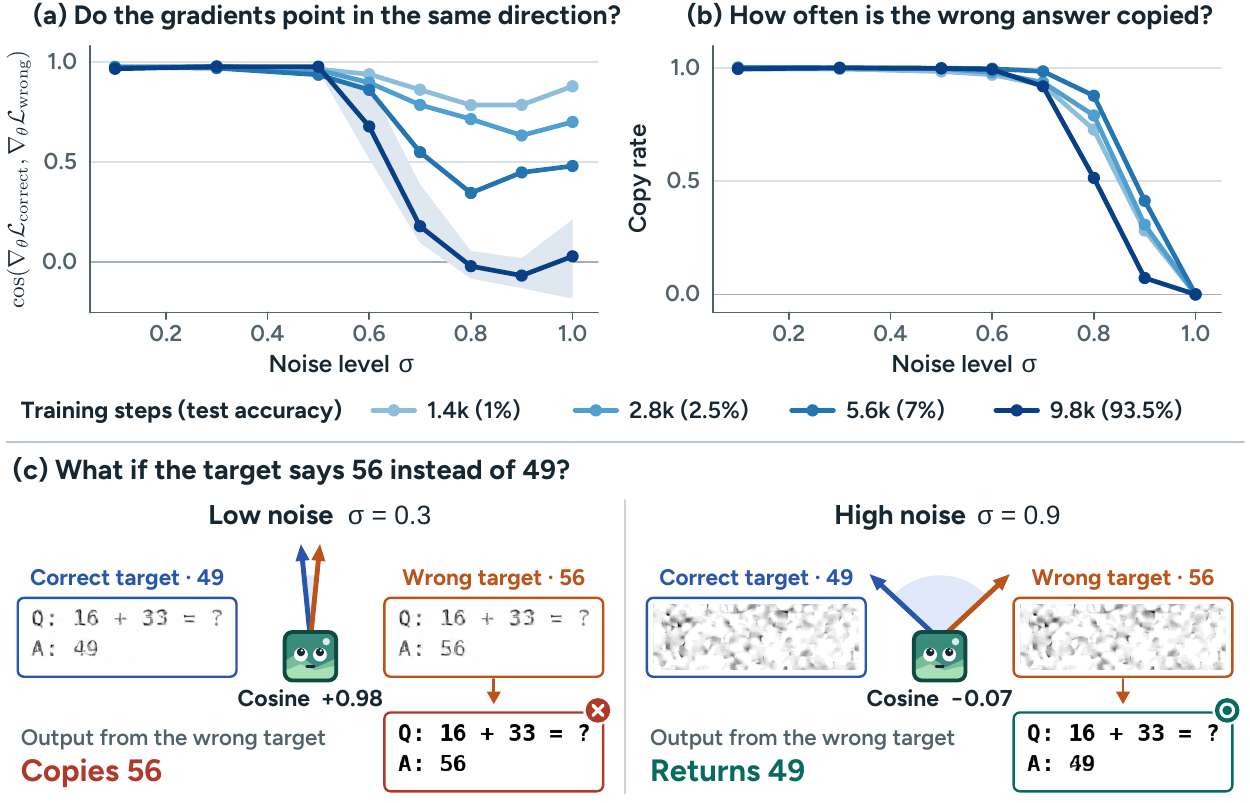}
  \caption{\textbf{Gradient similarity and answer copying.}
  (a) With matched questions and noise, correct and wrong targets yield nearly parallel gradients at low noise.
  (b) The copy rate is the fraction of predictions that exactly match the wrong answer $W$. Both plots show four checkpoints of a uniform-noise model (test accuracy in parentheses).
  (c) The arrows show the angle between the batch gradients in (a) at 9.8k steps. Given a noisy 56 for $16+33$, the model predicts 56 at $\sigma=0.3$ and 49 at $\sigma=0.9$.}
  \label{fig:noise-gradsim}
\end{figure*}

For a training question with answer $A$, the \emph{correct} sample $z_\mathrm{correct}$ is its encoded target canvas, and the \emph{wrong} sample $z_\mathrm{wrong}$ writes another answer $W$ in its place, such as 49 and 56 for 16 + 33 in \cref{fig:noise-gradsim}c.
We use every $W$ with $1\leq|W-A|\leq10$ and as many digits as $A$, and give both samples the same source canvas $c$, noise $\epsilon$ and level $\sigma$.
To train every noise level equally often, we use a model trained with $\sigma\sim\mathcal{U}(0.02, 1)$ and 8,960 of its training questions.
With the residual $r = v_\theta(x_\sigma, \sigma, c) - (\epsilon - z)$ of \cref{eq:flow}, we average the loss over the 24 answer tokens $\mathcal{A}$ and a batch $\mathcal{B}$ of 64 questions,
\begin{equation}
  \mathcal{L}(\theta;\sigma) = \frac{1}{|\mathcal{B}|\,|\mathcal{A}|} \sum_{q\in\mathcal{B}} \sum_{i\in\mathcal{A}} \|r_i\|^2 ,
  \label{eq:loss}
\end{equation}
once for the correct and once for the wrong samples.
With $g_\mathrm{correct}$ and $g_\mathrm{wrong}$ the two gradients over all 561M parameters, the gradient similarity at level $\sigma$ is\gfill{ then given by}
\begin{equation}
  \mathrm{sim}(\sigma) = \cos\big(g_\mathrm{correct}, g_\mathrm{wrong}\big).
\end{equation}

\Cref{fig:noise-gradsim}a shows the result.
At low noise the two gradients stay nearly identical at every checkpoint.
At high noise they begin to separate before the model has learned the sum, and the gap widens as training proceeds.
\Cref{fig:noise-gradsim}b shows that below $\sigma\approx0.7$ the model copies the written answer, and \cref{fig:noise-gradsim}c gives one example.
The model is thus likely to learn the arithmetic only where the two gradients differ.\gfill{ We examine this in the following ablation over the shift.}

\paragraph{Shift ablation.}
\label{sec:noise-shift}

\begin{figure}[htbp]
  \centering
  \begin{minipage}[t]{0.551\textwidth}\vspace{0pt}%
    \centering
    \begin{subfigure}[t]{0.38\linewidth}
      \includegraphics[width=\linewidth,trim={0bp 0bp 144bp 1bp},clip]{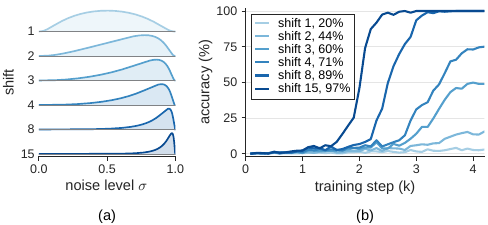}
    \end{subfigure}\hfill%
    \begin{subfigure}[t]{0.596\linewidth}
      \includegraphics[width=\linewidth,trim={93bp 0bp 0bp 1bp},clip]{fig/noise_shift.pdf}
    \end{subfigure}
  \end{minipage}\hfill%
  \begin{minipage}[t]{0.417\textwidth}\vspace{1.5pt}%
    \sidecaptionstyle
    \caption{\textbf{Effect of the noise shift.}\\[3pt]
    (a) Each curve shows the distribution of noise levels for one shift, scaled to its peak.\\[3pt]
    (b) We plot test accuracy on simple addition averaged across seeds. Each percentage in the legend gives the share of training samples with $\sigma>0.7$. The model learns to add only when enough training samples fall in the range where the two gradients differ.}
    \label{fig:noise-shift}
  \end{minipage}
\end{figure}

If the model learns to compute only where the two gradients differ, a good schedule is one that spends enough of its training at these noise levels.
We test this by increasing only the shift $s$, which moves the training distribution of $\sigma$ toward pure noise, as \cref{fig:noise-shift}a shows.
\Cref{fig:noise-shift}b shows that small shifts barely learn the sum within the budget, and large shifts solve the task in every run.
The large shifts are the ones that place most of their training samples where the gradients differ.
Among the shifts that solve it, the larger one learns earlier.
This order holds for simple addition. On stylized addition the best shift is smaller and changes with the latent, as \cref{fig:repr-shift}b shows.
\Cref{app:shift} lists all of these runs.

\subsection{Hypothesis 2: Latent Separation Predicts Generalization}
\label{sec:h2}
So far each answer has been drawn in a single way.
We now step to stylized addition, where one answer has many appearances instead of only a single one\gfill{ as it had before}.
\label{sec:repr}

\begin{figure*}[t]
  \centering
  \includegraphics[width=\linewidth]{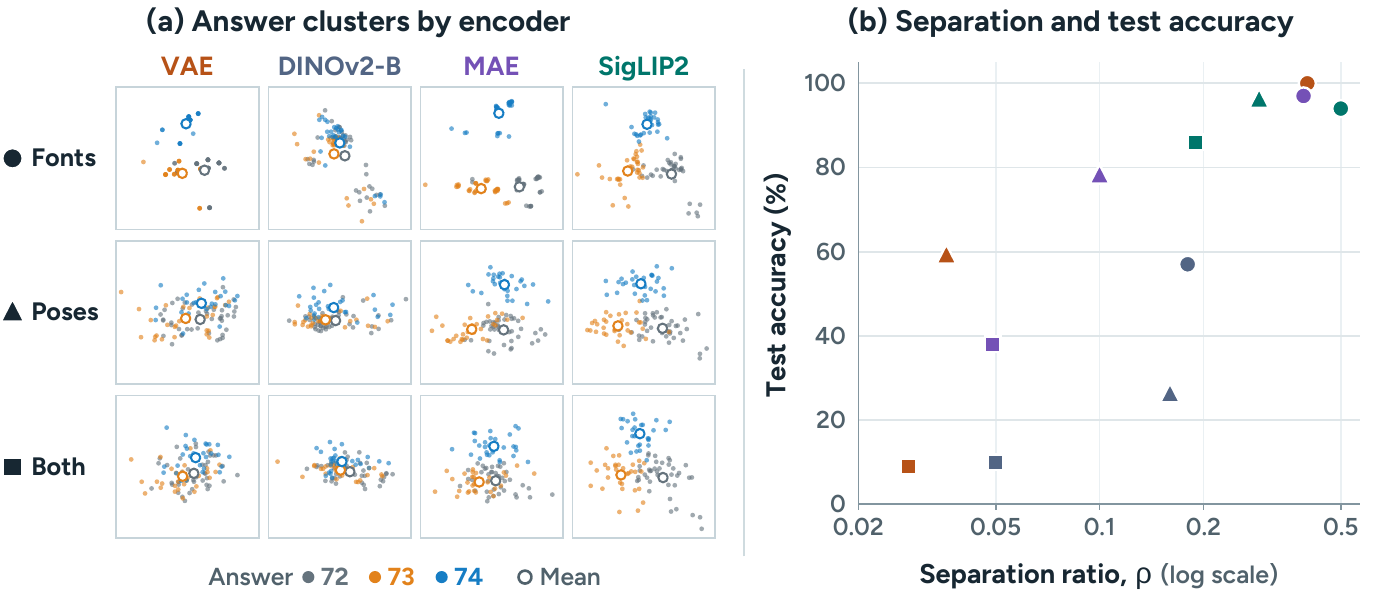}
  \caption{\textbf{Answer separation and generalization on stylized addition.}
  (a) Each dot is a rendering of 72, 73 or 74 projected onto the plane through the three answer means (rings). Each column has its own scale.
  (b) Each cell in (a) gives one point, colored by encoder and shaped by row. We compute $\rho$ over all neighboring answers (\cref{eq:ratio}) and report test accuracy at $K=1$.}
  \label{fig:repr-cloud}
\end{figure*}%
\begin{figure*}[t]
  \centering
  \includegraphics[width=\linewidth]{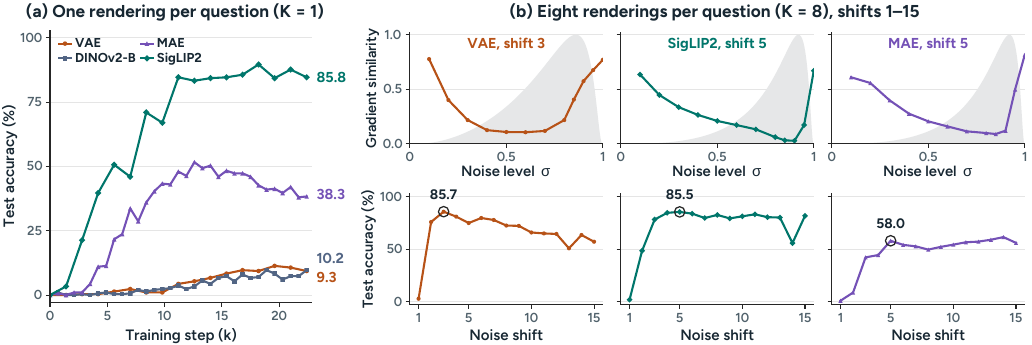}
  \caption{\textbf{Stylized addition on different latents.}
  (a) Test accuracy during training with $K=1$ on four frozen latents. The number at the end of a curve is its final accuracy, and DINOv2-B is decoded with a decoder fine-tuned on our canvases.
  (b) $K=8$ on three latents. Top: gradient similarity between two samples that differ only in the answer digit, for the model trained with the circled shift, with the training distribution of the noise level of this shift shaded. Bottom: final test accuracy for every shift from 1 to 15, one run each. The circle marks the best shift, and for MAE the shift from which its accuracy levels off.
  With $K=1$ only SigLIP2 solves the task. With $K=8$ the similarity recovers close to pure noise, and the best shift is smaller than on simple addition.\gfill{ Both parts use the same colors for the latents.}}
  \label{fig:repr-phenomenon}\label{fig:teaser-ss-ma}\label{fig:repr-shift}
\end{figure*}

\Cref{fig:repr-cloud} shows that with shift 15 on the VAE latent and one rendering per question, $K=1$, the accuracy falls from varying only the font, to only the placement, to both.
In the same figure, the renderings of three neighboring answers overlap more in the VAE latent as the appearance varies more.
To test whether the latent causes the failure, we train the same model on three representation encoders, SigLIP2~\cite{tschannen2025siglip}, MAE~\cite{he2022masked} and DINOv2-B~\cite{oquab2024dinov2}.
\Cref{fig:repr-phenomenon}a shows that SigLIP2 solves the task, MAE learns it in part, and DINOv2-B fails like the VAE.
\Cref{app:memo} shows that with $K=1$ the VAE model memorizes its training set.
More renderings help, and with $K=8$ the VAE rises to 62.7\% and MAE to 56.0\%, while SigLIP2 and DINOv2-B stay at 81.9\% and 11.2\%.
Across all four encoders, varying both font and pose gives lower test accuracy than varying either alone (\cref{fig:repr-cloud}).

\label{sec:repr-ssma}

\paragraph{Measuring the overlap.}
To quantify the overlap, we write each training target $z_i$ as the mean latent of its answer $a_i$ plus an appearance residual $r_i$\gfill{, which we write as follows},
\begin{equation}
  z_i = \mu(a_i) + r_i .
  \label{eq:decomp}
\end{equation}

At high noise the model regresses onto the conditional mean of the target.
For a new question, whose appearance it cannot know, its best prediction is therefore the mean latent $\mu(a)$ of the answer.
The rule thus helps on a new question only if these means remain distinguishable.
Two neighboring answers $a$ and $a+1$ lie $\|\mu(a)-\mu(a+1)\|^2$ apart, and the appearance spreads the renderings of one answer by $V = \mathbb{E}_i\,\|r_i\|^2$.
We compare the two through their ratio, averaged over the set $\mathcal{P}$ of all pairs of neighboring answers\gfill{, which gives the following measure},
\begin{equation}
  \rho = \frac{1}{|\mathcal{P}|} \sum_{(a,\,a+1)\in\mathcal{P}} \frac{\|\mu(a)-\mu(a+1)\|^2}{V} .
  \label{eq:ratio}
\end{equation}
A large $\rho$ means that neighboring answers stay apart despite the variation in appearance.
We compute it on the answer tokens, after subtracting the latent of the same canvas without the answer.
\Cref{fig:repr-cloud}b compares $\rho$ with test accuracy across the twelve conditions.
Adding pose variation to font variation lowers both $\rho$ and accuracy for all four encoders.
This suggests that the rule carries over to new questions only if the means of different answers stay apart after the appearance is averaged out.\gfill{ We look at this more closely below.}

\paragraph{The best shift follows the gradients.}
\label{sec:repr-shift}
With $K=8$ renderings per question the model no longer memorizes, and we ask which shift each latent needs.
We train the MMDiT with every shift from 1 to 15 on the VAE, SigLIP2 and MAE latents, and measure the gradient similarity of \cref{sec:noise-gradsim} on the final models.
\Cref{fig:repr-shift}b shows the result.
On simple addition the two gradients keep separating as the noise grows.
On stylized addition they separate only at intermediate noise, and the similarity recovers close to pure noise in all three latents.
Training there no longer helps, so the best shift is smaller than on simple addition, 3 for the VAE and 5 for SigLIP2.
A good shift thus places the training noise where the gradients differ\gfill{, as in the previous subsection}.

\setlength{\parskip}{5pt plus 3pt minus 1pt}
\setlength{\floatsep}{11pt plus 2pt minus 2pt}
\setlength{\textfloatsep}{12pt plus 3pt minus 2pt}
\renewcommand{\floatpagefraction}{.87}
\renewcommand{\topfraction}{.88}
\renewcommand{\bottomfraction}{.82}
\renewcommand{\textfraction}{.10}
\begingroup
\setlength{\intextsep}{10pt plus 2pt minus 1pt}
\setlength{\parskip}{5pt plus 2pt minus 1pt}
\widowpenalties 2 10000 0\relax
\titlespacing*{\subsection}{0pt}{1.3\baselineskip}{0.5\baselineskip}
\titlespacing*{\paragraph}{0pt}{0.58\baselineskip}{1em}

\subsection{Hypothesis 3: Factorization as an Inductive Bias}
\label{sec:h3}\label{sec:arnf}
So far the generator has been the same MMDiT, and only its objective and its latent have changed.
We now change the last choice, the architecture.
The MMDiT denoises the whole canvas jointly, whereas a language model generates one token after another, each given the tokens before it.
We compare it with two autoregressive generators.
AR DiT generates the tokens in raster order with an autoregressive transformer and predicts each with a small denoising head~\cite{li2024autoregressive}, trained with the velocity loss of \cref{eq:flow}.
STARFlow~\cite{gu2025starflow} is its counterpart trained by likelihood, an autoregressive normalizing flow with the same order.
We ask how much each of the three depends on the control of its noise\gfill{ in the experiments below}.

\begin{figure*}[t]
  \centering
  \includegraphics[width=\linewidth]{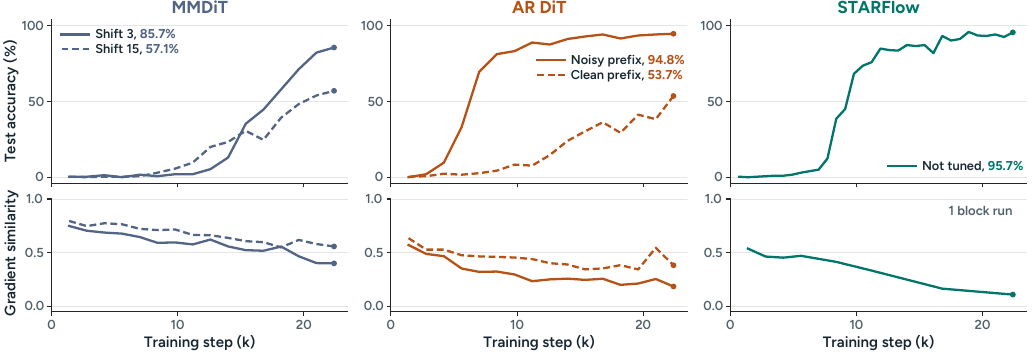}
  \caption{\textbf{Training on stylized addition ($K=8$).} Top, test accuracy with final values in the legends. Bottom, gradient similarity for correct and wrong answers on training images, averaged over noise levels (one block for STARFlow). For MMDiT and AR DiT, the more accurate setting has lower similarity.}
  \label{fig:gen-tune}
\end{figure*}

\paragraph{Noise control.}
\Cref{tab:ar} and \cref{fig:gen-tune} compare the three generators on stylized addition.
The MMDiT needs the right shift.
Shift 15, which solves simple addition, reaches only 57.1\% here, so the shift has to be searched again for each task.
AR DiT needs noise on its prefix.
With a clean prefix, as in a language model, it stays far behind whatever the shift of its head, and with the Gaussian noise of STARFlow on its prefix it reaches 94.8\%.
STARFlow matches this accuracy without any tuning.
It also adds Gaussian noise to its latents, but at one fixed level that we take from~\cite{gu2025starflow}, with no schedule to choose.\gfill{ The next paragraph looks more closely at the prefix.}

\begin{table}[htbp]
  \centering
  \begin{minipage}[t]{0.65\linewidth}\vspace{0pt}%
    \small
    \setlength{\tabcolsep}{3pt}
    \renewcommand{\arraystretch}{1.23}
    \begin{tabular*}{\linewidth}{@{\extracolsep{\fill}}llc@{}}
      \toprule
      Generator & Noise Setting & Accuracy (\%) \\
      \midrule
      MMDiT & Shift 1 & 2.8 \\
      & Shift 3 & 85.7 \\
      & Shift 15 & 57.1 \\
      \midrule
      AR DiT & Clean Prefix, Shift 1 & 23.9 \\
      & Clean Prefix, Shift 15 & 53.7 \\
      & Noisy Prefix, Shift 15 & 94.8 \\
      \midrule
      STARFlow & Default, Not Tuned & 95.7 \\
      \bottomrule
    \end{tabular*}
  \end{minipage}\hfill%
  \begin{minipage}[t]{0.317\linewidth}\vspace{1.2pt}%
    \sidecaptionstyle
    \caption{\textbf{Stylized addition.}\\[5pt]
      Each row reports one run on 1,000 test questions with $K=8$ in the VAE latent.\\[5pt]
      For AR DiT, the shift applies to the denoising head.\\[5pt]
      The noisy prefix uses the same Gaussian noise as STARFlow~\cite{gu2025starflow}.}\label{tab:ar}
  \end{minipage}
\end{table}

\paragraph{Why the prefix needs noise.}
A denoiser restores its target from a noisy copy, so the answer is already part of its input.
In AR DiT the target reaches the input twice, through the prefix and through the noisy copy of the token being predicted.
A model that reads the answer from its input does not have to compute it.
The VAE spreads each glyph over neighboring tokens, so a trace of the answer enters the prefix before the glyph is written.
A plausible reason for the gain is that noise on the prefix covers most of this trace.
STARFlow instead maximizes the likelihood of each token given the previous ones, and the token it predicts is never an input.

\paragraph{Text continuation.}
We now step from addition to text continuation, where every word depends on the words before it, so the order of generation should matter.
\Cref{tab:tiny} shows that the MMDiT stays far from fluent, and that AR DiT with a noisy prefix is more fluent but still behind.
STARFlow of the same size in the same latent is the most fluent, and how fluent depends on its order.
A line of text spans two rows of tokens, so in raster order the model writes the upper halves of all characters of a line before any lower half.
In column order it reads the two rows column by column, and fluency rises from 65\% to 90\%, the level of a character-level language model.
This may be because the patch grid splits many characters across tokens, and the column order generates the pieces of a character right after one another.

\begin{table}[htbp]
  \centering
  \begin{minipage}[t]{0.65\linewidth}\vspace{0pt}%
    \small
    \setlength{\tabcolsep}{3pt}
    \renewcommand{\arraystretch}{1.23}
    \begin{tabular*}{\linewidth}{@{\extracolsep{\fill}}lcc@{}}
      \toprule
      Model & Fluency (\%)\,$\uparrow$ & PPL\,$\downarrow$ \\
      \midrule
      MMDiT, Shift 15 & 21.8 & 245.5 \\
      AR DiT, Noisy Prefix & 51.5 & 72.4 \\
      STARFlow, Raster & 65.0 & 50.8 \\
      STARFlow, by Column & 90 & 16 \\
      \midrule
      Character-level LM & 90 & 18 \\
      True Continuation & 99.5 & 9.0 \\
      \bottomrule
    \end{tabular*}
  \end{minipage}\hfill%
  \begin{minipage}[t]{0.317\linewidth}\vspace{1.2pt}%
    \sidecaptionstyle
    \caption{\textbf{Text continuation.}\\[5pt]
      We measure fluency and perplexity (PPL) on 200 test prefixes from TinyStories.\\[5pt]
      Higher fluency and lower perplexity are better.\\[5pt]
      \Cref{fig:tiny} shows how three of the models continue the same test prefix.}\label{tab:tiny}
  \end{minipage}
\end{table}

\begin{figure*}[!t]
  \centering
  \includegraphics[width=\linewidth]{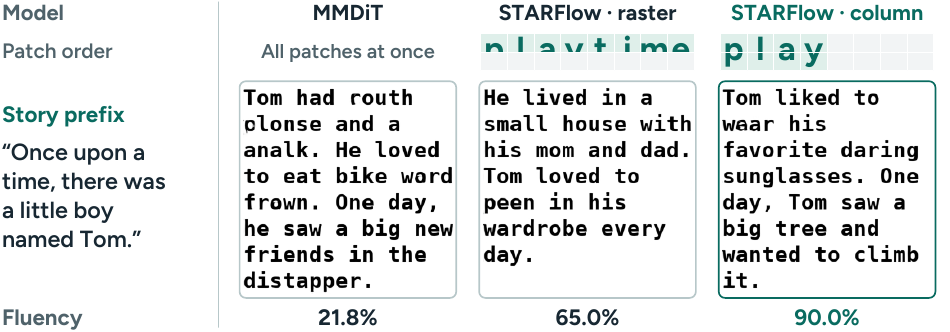}
  \caption{\textbf{Generation order on rendered stories.} The grids illustrate how much of the word ``playtime'' is visible after half the patches in raster and column order. Each model continues the same story prefix. Fluency scores summarize the evaluation on 200 test prefixes (\cref{tab:tiny}).}
  \label{fig:tiny}
\end{figure*}

\endgroup 

\subsection{Extension: Visual Scratchpads}
\label{sec:mul}
\begin{figure}[htbp]
  \centering
  \begin{minipage}[t]{0.641\textwidth}\vspace{0pt}%
    \centering
    \includegraphics[width=\linewidth,trim={3bp 0bp 2bp 0bp},clip]{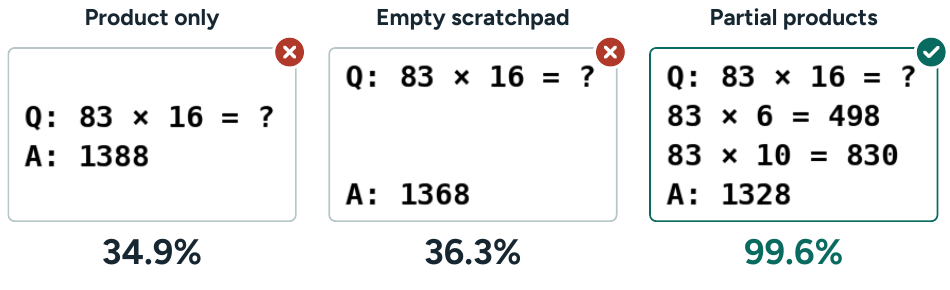}
  \end{minipage}\hfill%
  \begin{minipage}[t]{0.327\textwidth}\vspace{1.2pt}%
    \sidecaptionstyle
    \caption{\textbf{Multiplication with a visual scratchpad.}\\ For $83\times16$, only the model that writes both partial products gets the answer right. Scores show final-answer accuracy on all 809 held-out questions at shift 15.}
    \label{fig:mul}\label{fig:app-mul}
  \end{minipage}
\end{figure}

All tasks so far ask for the answer alone.
We also test two-digit multiplication, where the middle digits of the product collect carries from several partial products.
We train the same MMDiT on the VAE latent with shift 15.
When the target image shows only the product, the model reaches 34.9\% on held-out questions, and a deeper or a wider model does not change this.
\Cref{fig:mul} shows that its products are legible but wrong.
We then write the two partial products between the question and the answer in the same target image, as a scratchpad.
The model now writes the partial products and the product together and reaches 99.6\%.
The gain does not come from the layout, since a target with two empty lines in their place reaches 36.3\%.
An image can thus hold intermediate steps, and the model learns to use them as an inner chain of thought while it generates.
\Cref{app:mul} gives the data, all runs and the learning curves.

\section{Conclusion}
\label{sec:conclusion}

We ask what decides whether an image generator computes the text it draws or only renders it.
Three design choices shape the outcome.
The noise schedule sets how fast the model learns to compute, since the sum is taught only where the gradients of a correct and a wrong answer differ.
The latent decides how well the rule carries over when an answer has many appearances.
The architecture decides how much noise control is needed. The diffusion model needs the right shift and its autoregressive variant the right noise on its prefix, whereas STARFlow needs neither.
Intermediate steps written in the same image let the diffusion model solve multiplication.
These findings suggest that each choice should be made with the content a model has to learn in mind, and not only image quality.
All models are trained from scratch on synthetic images.
Our results on autoregressive generators and on rendered text are only first steps toward a much broader\gfill{ and more systematic} study of what image generators can learn to reason.

\section*{Acknowledgement}
We thank Yuchen Zhou and Jiayuan Mao for their helpful discussions on the idea of this work.

{
    \small
    \setlength{\bibsep}{4pt plus 1pt minus 1pt}

}

\clearpage
\ifdefined\preprintmode\else
\setcounter{page}{1}
\maketitlesupplementary
\fi
\appendix
\crefalias{section}{appendix}
\crefalias{subsection}{appendix}
\setcounter{figure}{0}\renewcommand{\thefigure}{A\arabic{figure}}
\setcounter{table}{0}\renewcommand{\thetable}{A\arabic{table}}
\setcounter{equation}{0}\renewcommand{\theequation}{A\arabic{equation}}

\setlength{\parskip}{4pt plus 1pt minus 1pt}
\setlength{\intextsep}{10pt plus 3pt minus 2pt}
\setlength{\textfloatsep}{11pt plus 3pt minus 2pt}
\setlength{\floatsep}{10pt plus 3pt minus 2pt}
\section{Setup and Evaluation}
\label{app:setup}

The main text states its setup only briefly. We give the full settings here, and then explain how the template reader judges whether a generated answer is legible\gfill{ or not}.

\subsection{Training and Evaluation Details}
\label{app:train}
\label{sec:setup-train}

\paragraph{Training.}
\Cref{tab:app-setup} lists the configuration shared by all runs.
Simple addition is trained for 4.2k steps.
Stylized addition is trained for 22.4k steps, and text continuation for 100k.
Unless seeds are stated, every curve and table entry here comes from a single run.

\begin{table}[h]
  \centering
  \small
  \setlength{\tabcolsep}{5pt}
  \caption{\textbf{Configuration.} The upper part is shared by all runs. The lower part lists what differs for STARFlow.\gfill{ The values in this table apply to all experiments unless stated otherwise.}}
  \label{tab:app-setup}
  \renewcommand{\arraystretch}{1.04}
  \begin{tabular*}{\linewidth}{@{\extracolsep{\fill}}ll@{}}
    \toprule
    \textbf{Setting} & \textbf{Value} \\
    \midrule
    Optimizer & AdamW, no weight decay \\
    Learning rate & $2\times10^{-4}$, cosine decay to zero \\
    Warm-up & 500 steps \\
    Batch size & 64 \\
    Gradient clipping & 1.0 \\
    Canvas & $256\times256$ pixels \\
    Font & 28-px monospace unless stylized \\
    Latent grid & $16\times16$ tokens per canvas \\
    Latent channels & 64 (VAE), 768 (DINOv2-B and MAE), 1152 (SigLIP2) \\
    MMDiT & 12 blocks, width 1152, 561M parameters \\
    Sampling & 24 Euler steps \\
    \midrule
    STARFlow & 566M parameters, width 1536 \\
    \quad Architecture & One deep block of 14 layers and three shallow blocks of 2 layers each \\
    \quad Noise & $\sigma=0.3$ on the answer canvas \\
    \quad Learning rate & $3\times10^{-4}$, constant \\
    \quad Sampling & One pass, then one denoising step \\
    \bottomrule
  \end{tabular*}
\end{table}

\paragraph{Evaluation.}
On simple addition we follow learning every 100 steps on a fixed subset of the test questions.
An answer is \emph{correct} if Qwen3-VL-2B~\cite{bai2025qwen3vl} OCR reads the true sum on the answer line.
It is \emph{legible} if the template reader of \cref{app:reader} finds one rendered answer that fits the answer region clearly better than any other.
Final accuracy is the exact-match rate of the same OCR over all 1,000 test questions.\gfill{ Both numbers are read from the generated canvases alone.}

STARFlow follows~\cite{gu2025starflow} with the configuration of \cref{tab:app-setup}.
The question canvas enters as a clean latent, and the likelihood is computed on the noised answer canvas alone.

For text continuation, every model is in turn evaluated on 200 test prefixes after 100k training steps.
The MMDiT has 561M parameters and STARFlow 566M.
The character-level language model has 48M parameters and is trained on the text alone, and its row in the table averages its last five evaluations.
Fluency is judged by Qwen3-8B, and the perplexity is then computed with Qwen3-0.6B~\cite{yang2025qwen3}.\gfill{ These two models are used only for scoring the generated text.}

\begin{figure*}[t]
  \centering
  \includegraphics[width=\textwidth]{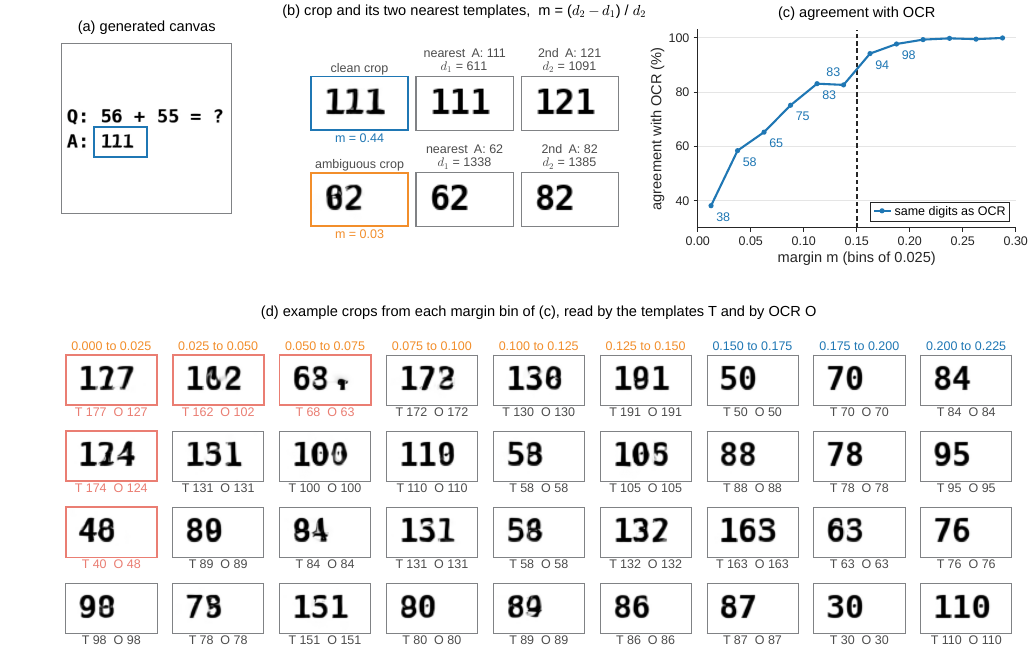}
  \caption{\textbf{Template reader.}
  (a) A generated canvas and its answer line.
  (b) A clean and an ambiguous crop next to their two nearest templates, with the distances $d_1$ and $d_2$ and the margin $m$.
  (c) Share of 26,200 generated answers on which the templates read the same digits as Qwen3-VL-2B OCR, in bins of margin, with the threshold 0.15 dashed.
  (d) Random crops from each margin bin of (c), with the reading of the templates T and of OCR O. Red frames mark crops on which the two differ, and the bins above the threshold are headed in blue.
  For display, (a), (b) and (d) show only the answer line, while the box of the reader also covers the bottom of the question line and the colon.
  Below a margin of 0.15 the reading is unreliable because the digits themselves are ambiguous\gfill{ in these particular crops}.}
  \label{fig:app-reader}
\end{figure*}

\paragraph{Robustness.}
More sampling steps do not raise the accuracy of the MMDiT.
With 250 steps instead of 24 from the same initial noise, the VAE model moves from 62.7\% to 54.2\% on stylized addition.
Simple addition is also learned from fewer questions.
Trained for the same number of steps on only 2,000 of its 9,000 training questions, the VAE model with shift 15 still reaches 99.8\% on the test set.\gfill{ We do not study the size of the training set any further.}

\subsection{Template Reader}
\label{app:reader}

The legibility curves of simple addition in \cref{fig:noise-phenomenon} are read with a template reader, while every accuracy is read by OCR.
\Cref{fig:app-reader} shows how the reader works and how we chose its threshold.
We crop a fixed box of $64\times96$ pixels around the answer line of the generated canvas, marked in \cref{fig:app-reader}a.
We then render the 199 possible answers ``A: 0'' to ``A: 198'' with the renderer of the dataset and crop them in the same way.
The reading is the template with the smallest pixel MSE to the crop, at distance $d_1$, and $d_2$ is the distance to the second nearest template.
We call $m = (d_2 - d_1)/d_2$ the margin of the reading.
A margin near zero therefore means that two templates fit the crop almost equally well, as is the case for the ambiguous crop of \cref{fig:app-reader}b.\gfill{ We use this margin below to decide which answers count as legible.}

To check that a large margin indeed marks a readable answer, we compare the reading of the templates with that of Qwen3-VL-2B OCR on 26,200 saved generations.
The two read the same digits for 98.6\% of them.
With this check in place, we now turn to the threshold that separates the legible from the illegible answers of a model.
An answer is legible if its margin exceeds 0.15, and \cref{fig:app-reader}c shows why we cut there.
Below this margin the two readers often disagree, because the digits themselves are ambiguous.
The crops of these bins in \cref{fig:app-reader}d show digits that blend two readings, such as a 7 and a 2.
Above it the two readers agree on at least 94\% of the answers in every bin.
Only 3.6\% of all answers fall below the threshold, and a higher one would also discard answers that are clearly readable.
The conclusion of \cref{sec:noise} does not depend on this particular choice.
At step 1,400, for instance, shift 1 already writes 91\% of its answers legibly, against 42\% for shift 15.\gfill{ This closes our description of the reader.}

\section{Noise Schedule}
\label{app:noise}

For the noise schedule, we first return to the shift ablation of \cref{sec:noise} with all of its training runs, and then look more closely at the gradient similarity that it builds on.

\subsection{Shift Ablation}
\label{app:shift}

\begin{figure*}[t]
  \centering
  \includegraphics[width=\textwidth]{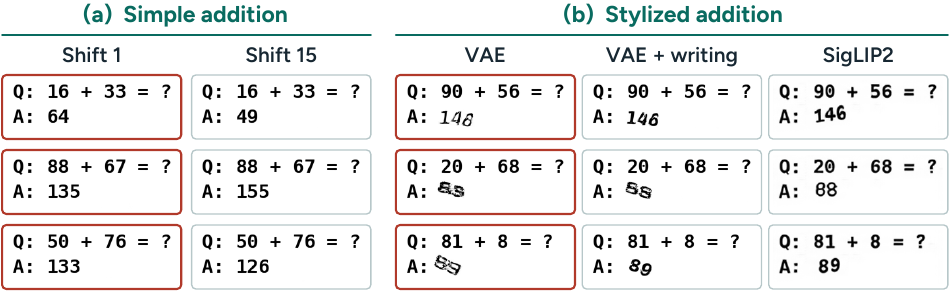}
  \caption{\textbf{Generated answers on held-out questions.} Red outlines mark answers scored as incorrect. (a) With shift 1, the model writes clear digits but gets the sum wrong. (b) On stylized addition ($K=8$), the VAE model can blend multiple renderings. A subsequent writing stage helps resolve individual glyphs.}
  \label{fig:qualitative}
\end{figure*}

\Cref{tab:app-shift} lists all of the runs of \cref{sec:noise-shift}.
Shifts 8 and 15 solve the task with every seed, while the outcome at shifts 2 to 4 depends on the seed.
Writing, in contrast, does not follow the shift.
Every shift writes 95\% of its answers legibly within 2.5k steps, and the small shifts are the earliest.
\Cref{fig:qualitative}a shows that shift 1 writes its answers as cleanly as shift 15, only with the wrong numbers.\gfill{ The details are given in the table and the figure that follow.}

\begin{table}[!b]
  \centering
  \small
  \setlength{\tabcolsep}{4pt}
  \caption{\textbf{Shift ablation on simple addition.} Final accuracy over the 1,000 test questions, read by Qwen3-VL-2B OCR, and the first step at which 95\% of the dense-evaluation answers are legible, read by the template reader, or correct, read by OCR. Steps in the last two columns are the mean over the seeds of a shift.\gfill{ All of the runs in this table share the remaining settings of the main text setup.}}
  \label{tab:app-shift}
  \renewcommand{\arraystretch}{1.085}
  \begin{tabular*}{\linewidth}{@{\extracolsep{\fill}}lrrrrrr@{}}
    \toprule
    & & \multicolumn{3}{c}{final accuracy (\%)} & \multicolumn{2}{c}{steps to 95\% (k)} \\
    \cmidrule(lr){3-5}\cmidrule(lr){6-7}
    shift & seeds & mean & min & max & legible & correct \\
    \midrule
  1 & 3 & 2.8 & 1.8 & 3.3 & 1.8 & not reached \\
  2 & 3 & 14.3 & 5.3 & 29.0 & 1.5 & not reached \\
  3 & 5 & 49.8 & 7.5 & 81.8 & 1.6 & not reached \\
  4 & 3 & 74.9 & 33.9 & 98.7 & 1.6 & 1 of 3 seeds \\
  8 & 3 & 99.8 & 99.8 & 99.9 & 2.5 & 3.0 \\
  15 & 3 & 99.9 & 99.8 & 100.0 & 2.3 & 2.3 \\
    \bottomrule
  \end{tabular*}
\end{table}

\begin{figure*}[!t]
  \centering
  \includegraphics[width=\linewidth]{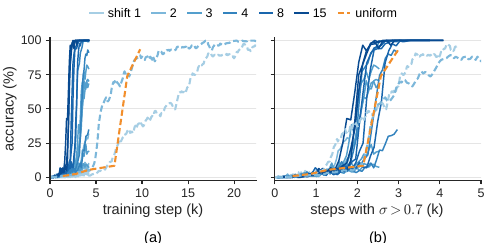}
  \caption{\textbf{Accuracy against the training steps where the gradients differ.}
  (a) Test accuracy during training for every run of \cref{tab:app-shift}, one line per seed. The dashed lines are the two runs of 22.4k steps at shifts 1 and 2, read by the template reader and averaged over five evaluations, and the uniform model.
  (b) The same curves against the number of training steps with $\sigma>0.7$, where the gradients of a correct and a wrong sample differ.
  The runs that learn the sum do so after a similar number of such steps, whatever the shift used.\gfill{ We discuss this figure in more detail in the text of this section.}}
  \label{fig:app-align}
\end{figure*}

Every run of \cref{tab:app-shift} stops at 4.2k steps, so the table measures how fast each shift learns the sum and not whether it can.
With 22.4k steps at a nearly constant learning rate, shift 1 reaches 97.0\% and shift 2 reaches 98.5\%.
A small shift therefore learns the sum, only far more slowly.
The runs also agree on how many steps the sum needs where the gradients differ.
\Cref{fig:app-align} plots every run against its number of training steps above $\sigma=0.7$.
The runs that learn the sum pass 50\% after about 2k such steps, while their total number of steps ranges from 1.9k to 12.5k.
The budget of 4.2k steps contains only 0.8k such steps at shift 1, fewer than any run needs.
At shifts 2 to 4 it contains about as many as needed, so their outcome depends on the seed.

A shift also changes the sampling steps, since sampling always follows the training schedule.
To separate the two effects, we sample final models of shift 1 and of shift 15 with the schedule of the other shift.
These are three seeds each from an earlier set of runs with the same recipe.
Averaged over the seeds, the shift 1 models reach 2.3\% with either sampling schedule and the shift 15 models 99.9\%.
The gap between the two shifts therefore comes from training.

We also train with shift 15 on one side of a noise level alone.
\Cref{tab:app-split} shows that the two models that train between $\sigma=0.7$ and $0.9$ learn the sum, and the two that never train there fail.
The canvases of the model above 0.7 are faint, and OCR still reads them.
A low-noise model can finish a canvas that it cannot start.
When the high-noise model samples down to the cut and the low-noise model takes over, nearly every answer is correct\gfill{, as the figure shows}.

\begin{table}[htbp]
  \centering
  \begin{minipage}[t]{0.505\textwidth}\vspace{0pt}%
    \small
    \setlength{\tabcolsep}{3pt}
    \renewcommand{\arraystretch}{1.165}
  \begin{tabular*}{\linewidth}{@{\extracolsep{\fill}}lrr@{}}
    \toprule
    Noise levels in training & Cut at 0.7 & Cut at 0.9 \\
    \midrule
    Above the cut & 97.9 & 25.5 \\
    Below the cut & 0.1 & 90.9 \\
    Above, then below & 98.9 & 99.9 \\
    \bottomrule
  \end{tabular*}
  \end{minipage}\hfill%
  \begin{minipage}[t]{0.463\textwidth}\vspace{-1pt}%
    \sidecaptionstyle
    \caption{\textbf{Noise cutoffs on simple addition.} We report test accuracy (\%) at shift 15. Each model trains only at noise levels above or below the specified cutoff. In the final row, the first model samples down to the cutoff and the second model completes the denoising process.}
    \label{tab:app-split}
  \end{minipage}
\end{table}

\subsection{Input and Residual in the Gradient Difference}
\label{app:hybrid}
\begin{table}[htbp]
  \centering
  \begin{minipage}[t]{0.512\textwidth}\vspace{0pt}%
    \small
    \setlength{\tabcolsep}{3pt}
    \renewcommand{\arraystretch}{1.04}
  \begin{tabular*}{\linewidth}{@{\extracolsep{\fill}}rrrr@{}}
    \toprule
    $\sigma$ & both & residual only & input only \\
    \midrule
    0.1 & 0.92 & 0.97 & 0.95 \\
    0.3 & 0.98 & 0.98 & 0.97 \\
    0.5 & 0.98 & 0.98 & 0.98 \\
    0.6 & 0.61 & 0.92 & 0.64 \\
    0.7 & 0.18 & 0.37 & 0.14 \\
    0.8 & $-0.02$ & 0.01 & 0.21 \\
    0.9 & $-0.04$ & 0.04 & 0.77 \\
    1.0 & 0.08 & 0.08 & 1.00 \\
    \bottomrule
  \end{tabular*}
  \end{minipage}\hfill%
  \begin{minipage}[t]{0.456\textwidth}\vspace{-1pt}%
    \sidecaptionstyle
    \caption{\textbf{Input and residual in the gradient difference.}\\[4pt]
    We measure gradient cosine similarity at 9.8k steps on 256 simple addition training questions. The first column of scores compares the gradients for correct and wrong answers.\\[4pt] In the last two columns, we swap either the residual or the input between the samples while keeping the other term fixed. We then measure how each swap affects the cosine similarity.}
    \label{tab:app-hybrid}
  \end{minipage}
\end{table}

\Cref{fig:noise-gradsim} shows that the gradients of a correct and a wrong sample separate at high noise.
Here we ask whether they separate through the input or through the residual.
Since the loss of \cref{eq:loss} is quadratic in the residual $r = v_\theta - v$, the chain rule gives\gfill{ the following}
\begin{equation}
  g = \frac{2}{|\mathcal{B}|\,|\mathcal{A}|} \sum_{q\in\mathcal{B}} \sum_{i\in\mathcal{A}} J_i^\top r_i ,
  \label{eq:grad}
\end{equation}
where $J_i = \partial v_{\theta,i}/\partial\theta$ is the Jacobian of the network output on answer token $i$.
A sample thus enters its gradient through the Jacobian, which depends on the input, and through the residual.
To separate the two, we compute a hybrid gradient $g_\mathrm{hyb}$ that uses the input of the correct sample and the residual of the wrong one.
Its cosine with $g_\mathrm{correct}$ changes only the residual, and its cosine with $g_\mathrm{wrong}$ changes only the input.
\Cref{tab:app-hybrid} gives both at step 9.8k.
Up to $\sigma=0.5$ neither factor changes the gradient, because the network copies either answer in the same way.
The drop near $\sigma=0.6$ comes mostly from the input, and from $\sigma=0.8$ on it comes mostly from the residual.
At $\sigma=1$ the two inputs are identical, so the residual alone separates the two gradients.

\section{Latent Representation}
\label{app:repr}

Stylized addition is the task studied in \cref{sec:h2}. We take it up first and then compare the four latents on simple addition\gfill{, the simplest of the tasks that we consider here}.

\subsection{Stylized Addition}
\label{app:memo}

\begin{figure*}[t]
  \centering
  \includegraphics[width=\textwidth]{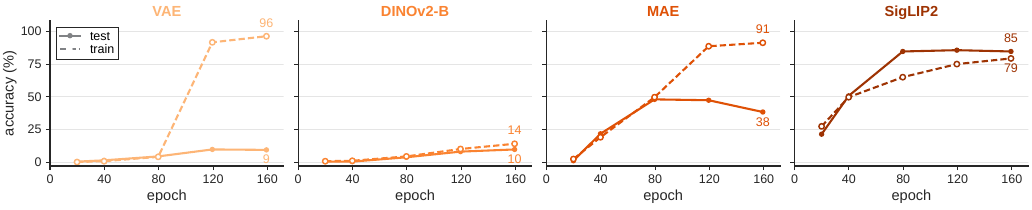}
  \caption{\textbf{Memorization on stylized addition with one rendering per question.} Accuracy on 300 training questions, dashed, and on 300 test questions, solid, during training, seed 42. The numbers give the final accuracy.
  The VAE fits its training renderings but fails on new questions, MAE learns part of the rule before it memorizes, and SigLIP2 does as well on new questions as on training ones.}
  \label{fig:repr-ssma}
\end{figure*}

\Cref{fig:repr-ssma} follows the four models of \cref{sec:repr-ssma} on 300 training and 300 test questions.
The VAE model answers nearly all of its training questions but few of the test questions, so it memorizes.
MAE first learns part of the rule, with train and test accuracy rising together, and then memorizes.
SigLIP2 does as well on new questions as on training ones.
It even scores lower on its training questions, because it redraws the rendering it stored for each of them, often in a hard font or pose that OCR misreads.
Three seeds of each model confirm the gap between the two latents, with 10.6\% for the VAE and 85.5\% for SigLIP2 on average\gfill{ over the seeds}.

DINOv2-B stays low on both sets, which says little about the model.
Its encoder keeps no glyph shape of a random font, and even a decoder trained on random fonts alone reproduces a single rendering legibly for only 33\% of the questions.
The other three decoders do so for more than 90\%.
More renderings per question do not help further within the same budget.
With $K=32$ the VAE model reaches 57.0\%, against 62.7\% with $K=8$\gfill{, as reported above}.

With $K=8$ the VAE model no longer memorizes, but it writes poorly.
\Cref{fig:qualitative}b shows that its wrong answers mostly blend two renderings of the right number.
At high noise the canvas carries no appearance, so the model regresses onto the average of the $K$ renderings, which is itself a blend.
Choosing one rendering can only be learned where part of a glyph is already on the canvas, at intermediate noise, and shift 15 spends most of its training above this range.
We therefore continue the model that was trained with shift 15 for two more epochs, with $\sigma$ drawn uniformly from one band.

\begin{figure*}[!t]
  \centering

  \includegraphics[width=\linewidth]{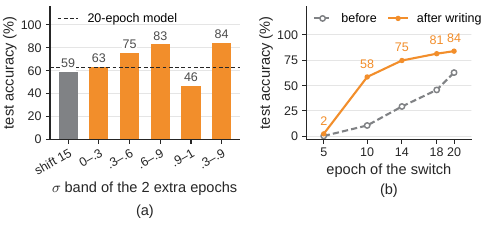}
  \caption{\textbf{Writing stage on stylized addition with $K=8$.} VAE latent, seed 42, on a fixed subset of the test questions.
  (a) Two more epochs on top of the model trained with shift 15 for 20 epochs, with $\sigma$ drawn uniformly from one band. The gray bar continues shift 15, and the dashed line is the model before.
  (b) Switching from shift 15 to $\sigma\sim\mathcal{U}(0.3, 0.9)$ after different numbers of epochs, before and after two writing epochs.
  Intermediate noise helps most, and only after the model has learned to compute the sum.}
  \label{fig:write}
\end{figure*}

\Cref{fig:write}a shows that the intermediate bands help most, raising the accuracy from 62.7\% to 83.8\% for $\sigma$ between 0.3 and 0.9.
The lowest band changes nothing at all, and the highest band lowers the accuracy.
\Cref{fig:write}b shows that this writing stage helps only once the sum is computed.
The earlier the switch, the lower the accuracy after writing, and a switch after 5 epochs, before the model computes any sum, leaves it near zero.
Within the same budget of 20 epochs, 18 epochs of shift 15 followed by 2 writing epochs raise the VAE model from 58.5\% to 80.6\% over three seeds, the level of SigLIP2.
The writing stage in turn leaves SigLIP2 and the memorizing $K=1$ model essentially unchanged, whose errors are not blends.

\subsection{Simple Addition on Four Latents}
\label{app:sched-latent}

On simple addition, where each question has a single target, the latent matters far less.
\Cref{tab:app-add-latent} shows that all four latents solve it with shift 15.
SigLIP2 learns it earliest, and MAE and DINOv2-B learn it later than the VAE latent.\gfill{ We do not pursue this comparison further here.}

\begin{table}[htbp]
  \centering
  \begin{minipage}[t]{0.51\textwidth}\vspace{0pt}%
    \small
    \setlength{\tabcolsep}{3pt}
    \renewcommand{\arraystretch}{1.13}
  \begin{tabular*}{\linewidth}{@{\extracolsep{\fill}}lrrr@{}}
    \toprule
    Latent & 1.4k steps & 2.1k steps & 5.6k steps \\
    \midrule
    VAE & 5.9 & 81.7 & 98.8 \\
    SigLIP2 & 95.4 & 99.9 & 99.9 \\
    MAE & 7.7 & 55.3 & 99.9 \\
    DINOv2-B & 3.3 & 28.7 & 100.0 \\
    \bottomrule
  \end{tabular*}
  \end{minipage}\hfill%
  \begin{minipage}[t]{0.458\textwidth}\vspace{-1pt}%
    \sidecaptionstyle
    \caption{\textbf{Simple addition on four latents.} With shift 15, we measure accuracy (\%) on 300 test questions at 1.4k and 2.1k steps and on all 1,000 at 5.6k. The VAE and SigLIP2 scores are averages across three random seeds. For MAE and DINOv2-B, we report the test accuracy from a single training run for each encoder.}
    \label{tab:app-add-latent}
  \end{minipage}
\end{table}

\gmlronly{\clearpage}
\section{Multiplication}
\label{app:mul}

This section gives the details of the multiplication task of \cref{sec:mul}.
Two-digit multiplication tests whether the recipe extends beyond addition.
The middle digits of the product collect carries from several partial products, so the product is harder to compute than a sum.
We render all 8,100 products of two two-digit numbers as in simple addition and split them by unordered operand pair into 7,291 training and 809 test questions.
The MMDiT is trained on the VAE latent with the configuration of \cref{tab:app-setup}, for 11.3k steps in total\gfill{ in every run listed below}.

\begin{table}[h]
  \centering
  \small
  \setlength{\tabcolsep}{6pt}
  \caption{\textbf{Two-digit multiplication.} Test accuracy in percent of the MMDiT on the VAE latent, on all 809 test questions.\gfill{ The rows of this table are discussed one by one in the text below it.}}
  \label{tab:app-mul}
  \begin{tabular*}{\linewidth}{@{\extracolsep{\fill}}lrrrr@{}}
    \toprule
    Target canvas & Blocks & Width & Shift & Accuracy (\%) \\
    \midrule
    Product only & 12 & 1152 & 15 & 34.9 \\
    Product only & 24 & 1152 & 15 & 39.2 \\
    Product only & 12 & 1536 & 15 & 38.4 \\
    Product only & 24 & 1536 & 15 & 30.7 \\
    Empty scratchpad & 12 & 1152 & 15 & 36.3 \\
    Scratchpad & 12 & 1152 & 15 & 99.6 \\
    Scratchpad & 12 & 1152 & 1 & 5.9 \\
    \bottomrule
  \end{tabular*}
\end{table}
\begin{figure}[htbp]
  \centering
  \begin{minipage}[t]{0.416\textwidth}\vspace{0pt}%
    \includegraphics[width=\linewidth]{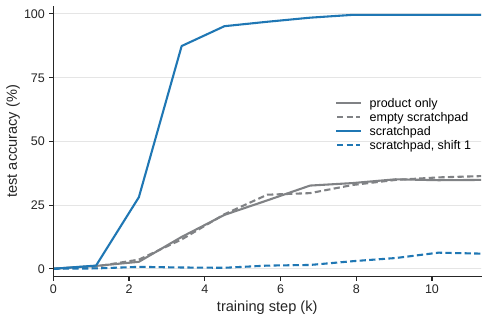}
  \end{minipage}\hfill%
  \begin{minipage}[t]{0.552\textwidth}\vspace{2pt}%
    \sidecaptionstyle
    \caption{\textbf{Multiplication during training.}\\[6pt]
    The curves compare four MMDiT models trained on the VAE latent, as listed in \cref{tab:app-mul}. All four use the network in \cref{tab:app-setup}. Each curve tracks the accuracy of the final answer over 11.3k training steps.\\[6pt]
    With shift 15, the model that writes both partial products learns to multiply early. Leaving the scratchpad empty gives similar accuracy to writing the product alone. With shift 1, the scratchpad model rarely gets the product right.}
    \label{fig:app-mul-curves}
  \end{minipage}
\end{figure}

\Cref{tab:app-mul} shows that the model fails when it writes the product directly, and a deeper or a wider model does not change this.
\Cref{fig:mul} shows that its answers are legible but wrong.
The first and the last digit of the product are almost always right, and the errors sit in the middle digits, which collect carries from several partial products\gfill{, as explained in the main text}.

We then add a scratchpad to the target canvas, two lines with the partial products between the question and the answer.
The same model now writes both partial products and then the correct product for nearly every held-out question.
The gain does not come from the layout, since a target with the same layout and two empty lines is no better than the direct one.
\Cref{fig:app-mul-curves} shows that the scratchpad model also learns far earlier.
The scratchpad still needs a suitable noise shift, and with shift 1 the model fails again\gfill{, as before in the main text}.

\end{document}